# Evaluating AI Large Language Models for Multimodal Sentiment Analysis: A Brief Inter-Rater Reliability Study of Political Expressions in X

José-María Gutiérrez-Martínez[1], Luis de-Marcos[1], Manuel Goyanes[2]

[1]Department of Computer Science. Universidad de Alcalá

[2]Department of Communication, Carlos III University of Madrid

José-María Gutiérrez-Martínez https://scholar.google.es/citations?user=4fn3gGYAAAAJ

Luis de-Marcos https://scholar.google.es/citations?user=PuFGwZ4AAAAJ

Manuel Goyanes https://scholar.google.es/citations?user=ouvI-lQAAAAJ

# Abstract

The emergence of large language models (LLMs) and their application to content analysis in the context of natural language processing (NLP) has opened new avenues for research. One promising area is the use of artificial intelligence for sentiment analysis, an increasingly popular empirical approach to understanding people’s emotions, attitudes, and opinions. In this study, we conduct an exploratory assessment of the sentiment inference capabilities of several leading large language models: ChatGPT, DeepSeek, Llama, Gemini, and Claude. Specifically, we analyze 195 political posts in the social media platform X related to the U.S. elections to compare model performance in sentiment classification tasks, benchmarking their judgments against human-coded ground truth. Results of the study reveal that the LLM majority decision of all LLMs outperformed individual models with an accuracy of 0.831 and Cohen’s Kappa of 0.662, compared to individual models, with Claude achieving the highest individual performance (accuracy 0.826, F1-score 0.823). Strong interrater agreement was observed among LLMs (Krippendorff’s Alpha 0.739), though alignment with human ground truth was lower (Alpha 0.660), with discrepancies often due to sarcasm and multimedia misinterpretation. Overall, the study contributes to current applications of artificial intelligence in the analysis of textual and visual data, suggesting that large language models can serve as reliable tools for automated sentiment classification when benchmarked against human coding, especially when their combined inference power is computed, as the collective judgment of LLMs outperform those of individual models.

# Evaluating AI Large Language Models for Multimodal Sentiment Analysis: A Brief Inter-Rater Reliability Study of Political Expressions in X

In recent years, the advent of artificial intelligence tools (most notably large language models such as ChatGPT) has sparked a growing body of scholarly research exploring their potential applications across a wide range of empirical domains (Andersen et al., 2025; Yasin et al., 2025; Semeraro, 2025; Pang et al., 2025). Among these applications, content analysis has emerged as a particularly promising avenue for the integration of artificial intelligence (Goyanes & de-Marcos, 2025). Indeed, as consistently shown in prior studies (Lee et al., 2022; Kheiri & Karimi, 2023; Reiss, 2023; Krugmann & Hartmann, 2024; Rathjea et al., 2024), artificial intelligence-assisted content analysis can significantly reduce the time and resources traditionally required for manual coding, thereby automating key interpretive processes involved in content inference.

Content analysis is defined as a systematic research method that enables the coding of textual, visual, or multimedia content, traditionally through human inference (Downe-Wamboldt, 1992). When applied with methodological rigor and following established procedures developed over the years (see, for instance, Berelson, 1952; Holsti, 1968; Bardin, 1986; Neuendorf, 2017), it provides a robust research protocol for addressing complex research questions across various disciplines (Krippendorff, 1990; Wimmer & Dominick, 2011).

Content analysis can take multiple forms, including word frequency counts, topic modeling, and various types of inferential analysis applied to textual or audiovisual materials (Hayes & Krippendorff, 2007). Among these approaches, sentiment analysis has gained particular prominence in recent years, largely due to the exponential growth of online content such as reviews (of products, services, podcasts, etc.), user comments, and social media posts (Rodríguez-Ibáñez et al., 2023). This rising interest reflects a broader effort by both scholars and practitioners to better understand public perceptions and attitudes toward a wide array of social, political, and cultural phenomena. Traditionally, sentiment analysis in many fields of social sciences was conducted manually (through human inference and established methodological procedures), but the emergence of computational tools and artificial intelligence has substantially streamlined this process.

The process of content analysis typically rests on two foundational concepts: reliability and validity (Potter & Levine-Donnerstein, 1999; Krippendorff, 2004; Matthes & Kohring, 2008; Oleinik et al., 2014; Soroka, 2014), both essential to producing sound inferences (Song et al., 2020). Reliability refers to the consistency of coding decisions or interpretations (Hayes & Krippendorff, 2007; Krippendorff, 2011; Freelon, 2013; Goyanes & Piñeiro-Naval, 2024). This is usually assessed by having independent human coders evaluate the same content to determine the extent of agreement in their judgments (Hayes & Krippendorff, 2007). Statistical measures such as Cohen’s Kappa and Krippendorff’s Alpha are commonly employed to quantify inter-coder agreement, offering thresholds that help determine whether observed levels of consistency are statistically acceptable (Zapf et al., 2016; Krippendorff, 2019; Marzi et al., 2024). In the absence of an objective ground truth or gold standard, one of the human coders (typically the most experienced or best trained) may serve as a reference point. High reliability in this context indicates that coders generate similar inferences, thereby reinforcing the robustness of the analytic process.

However, the use of computational tools to generate inferences introduces new challenges. A model may exhibit high reliability but low validity, that is, two computational systems might produce consistent but systematically incorrect outputs (a situation that, while also possible with human coders, is generally less common). In such cases, human-coded data can act as a proxy for ground truth, enabling researchers to assess both the reliability and the validity of automated outputs (Song et al., 2020; Belal et al., 2023). To efficiently manage large datasets, it is common practice for human coders to infer only a subset of the data, which is then used to benchmark the performance of various computational models included in the analysis (Song et al., 2020; Goyanes & Piñeiro-Naval, 2024).

Focusing specifically on sentiment analysis, prior literature has generally defined it as the human or computational examination of citizens’ sentiments, opinions, or attitudes toward particular phenomena or events, typically through the analysis of textual or audiovisual data (Liu, 2015; Cambria et al., 2017). The state-of-the-art literature has proposed a wide range of techniques for sentiment analysis, reflecting its growing relevance in recent research (Singh et al., 2017). These techniques vary depending on the computational approach used. Traditionally, the literature has consistently relied on both supervised and unsupervised methods, including various types of supervised machine learning classifiers (Singh, 2017; Antypas et al., 2023) and unsupervised approaches such as lexicon-based methods or grammatical and syntactic analysis of text (Tausczik & Pennebaker, 2010).

However, in recent years, the emergence of unsupervised large language models (such as ChatGPT and similar platforms) has demonstrated their potential as reliable tools for large-scale natural language process tasks (Acheampong et al., 2021; Jiao et al., 2023; Wu et al., 2023; Fitria, 2023). These models are capable of processing diverse textual data and producing accurate outputs for content analysis tasks, including the analysis of public sentiment (Fu et al., 2024; Lossio-Ventura, 2024). In addition, according to recent publications, the performance of ChatGPT for text analysis “may be superior to many existing methods of automated text analysis, since it achieves relatively high accuracy across many languages, requires no training data, and is easy to use with simple prompts and little coding experience” (Rathjea et al., 2024, p. 1). This finding, along with many other (Gilardi et al., 2023; Wang et al., 2024) that support similar conclusions, opens a promising avenue for future research at the intersection of computational methods and textual analysis (Wikerson & Casas, 2017; Jackson et al., 2022; Hoes et al., 2023; Domínguez-Díaz et al., 2024; Goyanes et al., 2024,), particularly in exploring how LLMs can be systematically integrated into established methodological protocols for coding textual data (Goyanes & de-Marcos, 2025).

Review of the existing literature suggests that LLMs may play now and in the future a crucial role in the textual analysis of massive datasets (Devlin et al., 2019; Jim et al., 2024; Du et al., 2024). However, despite the relevant findings in this subject (Fatouros et al., 2023), most recent studies primarily focus on experimentally assessing the inference accuracy of individual LLMs in natural language processing tasks, such as sentiment analysis (Rathjea et al., 2024; Amin et al., 2024). Few studies have evaluated, however, the consistency of multiple models when making inferences from textual data or have comparatively examined the inference accuracy and agreement between different LLMs and human benchmarks in real-world contexts, considering also multimodal resources. This is particularly important on social media platforms like X, where rhetorical expressions such as sarcasm, irony, ambiguity, and metaphorical thinking can mislead model inferences. Moreover, even fewer studies have investigated whether the consistency among different LLMs varies depending on whether their collective decisions align with or diverge from human judgments. Accordingly, our study proposes a series of research questions designed to advance our understanding of LLMs performance in sentiment analysis, presented in order of increasing analytical complexity.

First, RQ1 examines the baseline performance of LLMs to assess whether they can serve as reliable tools for sentiment analysis using textual data from social media posts on X. Specifically, it inquires: *RQ1) how accurately do state-of-the-art large language models classify sentiments in social media posts compared to human-established ground truth?* Next, our study offers a novel contribution by assessing the value of consensus among different LLMs in enhancing their aggregated capacity for sentiment classification from textual data. Accordingly, we ask: *RQ2) How does the inclusion of a majority decision among LLMs impact classification accuracy and reliability compared to individual model outputs?* Building on this, a follow-up question investigates the internal consistency of LLMs as well as the extent to which their outputs align with human judgments, therefore asking the following research question, *RQ3) To what extent do individual LLMs and their majority decision agree with each other and with human coders in sentiment classification?* As the final two steps, we first assess whether the level of agreement among LLMs is influenced by their alignment with human coders. This analysis helps determine whether a higher level of inter-model agreement can be interpreted as a sign of reliability, or whether LLMs might reach consensus even when collectively incorrect, thus leading to the following research question: *RQ4) Does the level of agreement among LLMs differ significantly between posts where their majority decision aligns with or diverges from human coding?* Finally, we examine the potential limitations of LLMs inferences by inquiring into the types of content characteristics that may lead to discrepancies between model and human judgments, *RQ5) What types of content characteristics (e.g., sarcasm, ambiguity, multimedia) lead to discrepancies between LLM classifications and human ground truth?*

# Method

## Data Collection

The dataset for this study was carefully assembled to evaluate the sentiment analysis capabilities of LLMs, rather than to comprehensively characterize the political discourse surrounding a specific figure or event. An initial dataset of 200 posts was extracted from the social media platform X, all associated with the hashtag #KamalaHarris (and/or direct @-

mentions of the account), including any accompanying media such as images, videos, and links. During data cleaning, 5 posts were removed because they consisted entirely of unrelated social media spam (e.g., cryptocurrency donation appeals, engagement bait, and non-political morning greetings) hijacking the trending hashtag. This resulted in a final analytical baseline of 195 valid political expressions. These posts were collected 48-hours immediately following the 2024 United States presidential elections, a timeframe selected to capture a concentrated burst of post-election reactions while ensuring the dataset remained manageable for detailed analysis. The sample included posts in eight different languages, as returned by the X API, with 152 in English and the other seven languages represented by only one to five messages each. The language of 30 posts could not be determined because they contained no text, only hashtags or other non-linguistic elements, such as emojis. The choice of the hashtag #KamalaHarris was driven by its association with the losing candidate in the election, as messages related to a defeated politician were anticipated to exhibit a broader range of sentiments—spanning disappointment, criticism, support, and neutrality—thereby providing a richer and more varied testbed for evaluating LLM coding performance. This study did not aim to extrapolate broader political narratives, which would require a significantly larger sample beyond the 195 messages collected, but rather to leverage this context as a challenging and diverse dataset for assessing automated sentiment analysis.

## Coding Framework

A structured coding framework was developed to classify the sentiment expressed in the X posts into three primary categories: positive, negative, and neutral. The ground truth was established through a rigorous double-coding process to ensure the highest level of validity and prevent any benchmarking bias toward the computational models. First, an experienced human coder manually annotated each of the 195 posts. To ensure reliability, a second independent human reviewer subsequently re-evaluated the entire dataset. The two independent coders then met to address the discrepancies observed (5), resolving them to yield a final, definitive, and unbiased ground truth of 195 posts against which the models were benchmarked. The text of posts in other languages was translated using Google Translate. Coders were also asked to analyze together all cases where the LLM majority disagreed with the ground truth (n = 33, including 4 ties) and qualitatively evaluate the causes of disagreement.

Five LLMs were selected to perform sentiment analysis on the dataset, each chosen to represent a diverse array of architectures and capabilities within the field of natural language processing. The models included ChatGPT (version GPT-4o-mini), DeepSeek (version DeepSeek-Reasoner), Llama (version Llama-3.3-70B), Gemini (version Gemini-1.5-Flash), and Claude (version Claude-3-5-Sonnet-20241022). These specific versions were employed based on their availability during the study period, their documented proficiency in language understanding tasks, and their relevance to current research in automated sentiment analysis. ChatGPT, developed by OpenAI, was included for its conversational finesse and adaptability across varied inputs. DeepSeek was selected for its reasoning-centric design, potentially advantageous for discerning subtle sentiment shifts. Llama, with its substantial 70-billion-parameter framework, was chosen to investigate the influence of model scale on classification outcomes. Gemini, a product of Google, offered a compact yet efficient processing approach, while Claude, from Anthropic, was incorporated for its emphasis on interpretability and safety, qualities that might enhance justification clarity. The selection of these models was motivated by the objective of testing a wide spectrum of LLM capabilities, from lightweight efficiency to large-scale complexity, to determine their effectiveness in sentiment classification against a human-established standard, rather than focusing on the political implications of the dataset itself.

The sentiment analysis procedure was designed as a two-phase process to evaluate the LLMs’ coding capabilities across text and available visual content. In the first phase, each model was prompted to classify the sentiment of an X post’s text as positive, negative, neutral, or undetermined, using a standardized JSON response format that included the sentiment label, a plain-English justification, and a certainty score ranging from 0% to 100%. The initial prompt was crafted for precision and consistency as follows: “Classify the sentiment as positive, negative, neutral, or undetermined. Do not include the words positive, negative, undetermined, or neutral in the response. Just use the symbols ‘+’, ‘-’, ‘=’, or ‘?’. Return the result as a JSON object with the following keys: sentiment, justification, and certainty.” In the second phase, whenever an initial classification yielded a neutral or undetermined sentiment, or a certainty score below 60%, and a static image was attached to the post, a reevaluation was triggered using a revised prompt: “Reevaluate the sentiment of this content. The initial evaluation was neutral or undetermined. Use the text and the image provided to help make a better decision,” followed by the original JSON instructions. Importantly, because only ChatGPT (GPT-4o-mini), Gemini (Gemini-1.5-Flash), and Claude (Claude-3.5-Sonnet) support native image inputs, only these three models underwent image-based reevaluation; DeepSeek (DeepSeek-Reasoner) and Llama (Llama-3.3-70B) operated strictly on textual inputs. Furthermore, external hyperlinks and embedded videos could not be accessed by any of the models, whereas human coders inspected all linked and audiovisual content. As a result, the study provides an exploratory comparison of vision-enabled and text-only LLMs operating on real-world multimodal social media posts, rather than a uniform multimodal benchmark. Data collected for this study are included as supplementary material SM1.

## Analysis Approach

To measure the reliability and performance of the LLMs, a suite of statistical metrics was applied. Cohen’s Kappa was calculated for pairwise comparisons between each LLM and the ground truth, as well as among the LLMs, to quantify agreement beyond chance and highlight individual model reliability. Krippendorff’s Alpha was computed to assess group-level agreement across multiple coders, providing a comprehensive metric that accommodates incomplete data and varying rater counts. Specific coder groups analyzed included all LLMs (to evaluate collective automated consistency), all LLMs plus their majority decision (to examine the effect of consensus on reliability), and LLMs plus the ground truth (to compare automated outputs with human judgment). These groupings were selected to systematically explore the dynamics of agreement within and between automated systems and human coders. Additionally, performance metrics including Accuracy (the proportion of correct classifications) and F1-Score (the harmonic mean of precision and recall, computed per class and weighted across categories) were calculated for each LLM against the ground truth to provide a detailed assessment of classification efficacy across the diverse sentiments present in the dataset.

Disagreement analysis was conducted through a dual quantitative and qualitative approach. Quantitatively, an analysis of variance (ANOVA) was used to compare the “agreement level”—defined as the maximum count of positive, negative, or neutral classifications divided by the total number of LLMs—between cases where the human coder and LLM majority aligned versus diverged, testing for significant differences in consensus strength. Qualitatively, the justifications provided by the human coders were scrutinized to uncover recurring themes or contextual factors driving discrepancies, such as the misidentification of tone, reliance on visual cues, or linguistic subtleties. This combined analysis showed the strengths and limitations of LLMs in handling the varied and emotionally charged content associated with a losing candidate’s post-election discourse, offering insights into their coding capabilities rather than the political narrative itself.

# Results

## Pairwise Metrics

The performance of five LLMs—ChatGPT, DeepSeek, Claude, Gemini, and Llama—along with their majority decision was assessed against the ground truth across 195 X posts (RQ1). Table 1 presents the pairwise metrics, including sentiment distributions, accuracy, weighted F1-scores, class-specific F1-scores, Cohen’s Kappa, and Krippendorff’s Alpha. Sentiment classifications varied, with Claude and DeepSeek identifying the most negatives (133 and 135, respectively), and Llama assigning the highest number of positives (44) and fewest neutrals (21). The LLM majority decision balanced these tendencies, yielding 32 positives, 130 negatives, 29 neutrals, and 4 ties. Accuracy ranged from 0.749 (DeepSeek) to 0.831 (LLM majority), with Claude (0.826) and Gemini (0.810) also performing strongly. Weighted F1-scores followed a similar pattern, peaking at 0.840 for the LLM majority and dipping to 0.747 for DeepSeek. Class-specific F1-scores highlighted Claude’s strength in negative classification (0.895), Gemini’s in neutral (0.800), and the LLM majority’s balanced performance across all classes (0.635 positive, 0.897 negative, 0.806 neutral).

Cohen’s Kappa, assessing agreement with the ground truth beyond chance, ranged from 0.487 (DeepSeek) to 0.662 (LLM majority), with Claude (0.640) and Gemini (0.623) showing robust individual agreement. Krippendorff’s Alpha, a pairwise reliability measure, peaked at 0.663 for the LLM majority and ranged from 0.488 (DeepSeek) to 0.641 (Claude) among individual models. The LLM majority outperformed individual models across all metrics, suggesting that consensus mitigates individual biases, enhancing reliability and accuracy. DeepSeek’s lower scores (e.g., accuracy 0.749, Kappa 0.487) may indicate difficulties with nuanced or context-dependent sentiments, while Claude’s high performance likely reflects its design emphasis on interpretability, making it adept at handling the dataset’s complexity.

## Interrater Agreement

Group-level interrater agreement was evaluated using Krippendorff’s Alpha and average pairwise Cohen’s Kappa across three coder configurations: all LLMs (five models), all LLMs plus their majority decision (RQ2), and LLMs plus the ground truth (RQ3). Table 2 summarizes these results, based on all 195 messages. The “All LLMs” group considering ties as missing achieved a Krippendorff’s Alpha of 0.739 and an average pairwise Kappa of 0.743, indicating substantial agreement among the automated models. Adding the majority decision (“All LLMs plus majority”) increased Alpha and Kappa to 0.760, suggesting that consensus enhances consistency by reconciling individual model differences. Including the ground truth with the LLMs (“LLMs plus GT”) resulted in a lower Alpha and Kappa of 0.660, still reflecting substantial agreement but indicating reduced cohesion, likely due to human-automation discrepancies.

The highest agreement occurred with the inclusion of the majority decision, highlighting its role in stabilizing automated outputs. The decline in agreement when incorporating the ground truth suggests that human judgments introduce variability—possibly from subjective interpretations of sarcasm or context—that LLMs align more consistently on among themselves. These findings indicate strong internal consistency among LLMs, with the majority decision optimizing agreement, though alignment with human perception remains a challenge.

## Disagreement Analysis

A one-way ANOVA examined differences in the “agreement level” (proportion of LLMs agreeing on a sentiment) between posts where the LLM majority agreed with the ground truth ($N = 162$) and disagreed ($N = 33$) (RQ4). The analysis revealed a significant effect ($F(1, 193) = 18.80$, $p < .001$), with an $R^2$ of 8.88%, indicating that 8.9% of agreement level variance is attributable to alignment with the ground truth. The mean agreement level was 0.931 (SD = 0.131, 95% CI [0.908, 0.954]) for agreeing cases, significantly higher than 0.806 (SD = 0.226, 95% CI [0.754, 0.858]) for disagreeing cases. The pooled standard deviation was 0.151, with equal variances assumed. This suggests that alignment with human coding corresponds to stronger LLM consensus, while disagreements reflect greater inter-model variability, possibly due to complex or ambiguous content.

Qualitative analysis of the reviewers’ justifications for the 33 disagreements identified key themes driving discrepancies (RQ5). Sarcasm frequently confounded LLMs, as evident in statements like “They are laughing at her because she hasn’t come out, and it shows in the OHH, which is sarcastic” and “It’s clear sarcasm indicating that Joe Biden made Kamala lose the elections,” where models misclassified mocking tones. Contextual ambiguity was another challenge, exemplified by “It seems to defend Kamala, confronting someone glad she lost,” where missing context led to errors. Media interpretation issues arose, such as “The link contains a video criticizing Trump’s opponents for spreading disinformation, supporting Trump and denigrating Kamala,” where LLMs failed to identify and integrate multimedia cues.

Positive sentiments often stemmed from defending Kamala Harris, as in “It seems to defend Kamala because it’s sad she lost and believes her opponents cheated,” while negatives involved ridicule, like “Saying a person who lost the elections is funny enough for a comedy show is negative toward her.” Political ambiguity further complicated classifications, as seen in “It seems against both sides.” Additional examples reinforced these patterns: “It’s positive because it provides a list of women relevant to the fight for rights and says the list continues, referring to Kamala” (missed positive intent), “The post encourages Kamala, saying those who voted for Trump are brainwashed and don’t think for themselves” (overlooked nuance), and “Clearly the whole text is sarcastic against Kamala” (missed sarcasm). These findings highlight LLMs’ struggles with sarcasm, incomplete context, and multimodal data, underscoring critical areas for improving alignment with human nuanced judgment.

## Discussion

The emergence and consolidation of large language models (LLMs) for content analysis tasks (Acheampong et al., 2021; Jiao et al., 2023; Wu et al., 2023; Goyanes & de-Marcos, 2025) has opened new avenues of research aimed at testing their potential performance and identifying their limitations, particularly in areas such as sentiment analysis (Singh et al., 2017; Rathjea et al., 2024; Amin et al., 2024). This study represents a step forward in that direction, offering new insights into how various LLMs currently available on the market (i.e., ChatGPT, DeepSeek, Llama, Gemini, and Claude) can infer users’ sentiments from social media posts. Specifically, we conducted a brief exploratory examination of sentiment classification tasks in a sample of political expressions on the social media platform X, related to the U.S. general elections. Consistent with prior literature on the topic (Rathjea et al., 2024; Amin et al., 2024), our findings provide strong evidence of the reliability of these unsupervised artificial intelligence models in approximating human judgments and producing comparable outputs. Below, we present the main findings of our study and discuss their potential implications for the literature at the intersection of artificial intelligence and content analysis (Liu, 2015; Cambria et al., 2017; Fu et al., 2024; Lossio-Ventura, 2024).

Regarding the accuracy of state-of-the-art large language models (LLMs) in classifying sentiments in social media posts compared to a human-established ground truth (RQ1), our findings reveal that Claude outperforms the other LLMs evaluated in this study. Specifically, Claude achieved the highest individual accuracy (0.823) and F1-score for negative sentiment (0.895), along with the strongest Cohen’s Kappa coefficient (0.641), indicating robust performance in sentiment classification. This finding has important implications for future studies analyzing political content on X or other social media platforms. Contrary to expectations, and despite the prominent role ChatGPT has played in recent literature on automated text analysis (Gilardi et al., 2023; Rathjea et al., 2024), our results show that Claude, demonstrates the strongest alignment with human-coded sentiment judgments. This alignment with the human benchmark may indicate not only that Claude is capable of accurate sentiment detection, but also that it may replicate the same interpretive biases or misclassifications that humans make. In other words, both correct and incorrect classifications are more closely aligned between the human coder and Claude than between the human coder and the other LLMs. However, this does not necessarily imply that the human inference is always accurate; it is also possible that the human coder is mistaken, and that another LLM (despite disagreeing with the human judgment) may, in fact, provide a more reliable interpretation of the sentiment. Future research should therefore continue using human-coded ground truth to evaluate the inference capabilities of LLMs, while also critically examining the validity of that ground truth. In the absence of a perfect ground truth, the human coder can only be considered a proxy for sentiment classification ground truth. Accordingly, our study can only conclude that Claude and the human coder exhibit the strongest alignment in their inferences.

Likewise, our findings also reveal DeepSeek’s comparatively lower performance. DeepSeek recorded the lowest accuracy (0.749), weighted F1-score (0.747), and Cohen’s Kappa (0.488), indicating difficulties in handling nuanced sentiment distinctions. As with Claude, and considering the number of cases examined, we can conclude that DeepSeek exhibited the lowest overall accuracy among all the LLMs included in the analysis and, therefore, the least consistency with human inferences.

Regarding how the inclusion of a majority decision among LLMs impacts classification accuracy and reliability compared to individual model outputs (RQ2), our results show that the highest overall performance is achieved when the inferences of all five LLMs are considered collectively. Although the gain in raw accuracy over the strongest individual model was modest (0.831 vs. 0.826 for Claude, across the 0.749–0.826 individual range), the majority decision yielded the highest weighted F1-score (0.840 vs. 0.747–0.823), Cohen’s Kappa (0.662 vs. 0.487–0.640), and balanced class-level performance. Crucially, this improvement reflects more than aggregating outputs from different vendors: the selected models span distinct model families, parameter scales, and design paradigms (ranging from reasoning-centric and lightweight text-only models to interpretability-oriented, vision-enabled systems). Much as human readers resolve ambiguous text by approaching it from alternative interpretive angles—and as traditional content analysis relies on multiple independent coders to reduce subjectivity—triangulating decisions across heterogeneous models helps offset individual interpretive biases and produce more stable classifications. Future research applying LLMs to sentiment analysis may therefore benefit from combining diverse model families rather than relying on a single system.

In relation to the extent of agreement among individual LLMs and between the models and human coders (RQ3), our findings show that the strongest interrater agreement occurred among the LLMs themselves. The “All LLMs” group exhibited substantial internal consistency, with a Krippendorff’s Alpha of 0.739 and an average pairwise Cohen’s Kappa of 0.743 (Table 2). However, when the human-coded ground truth was incorporated into the coder pool (“All LLMs + Ground Truth”), overall reliability decreased to an Alpha and average pairwise Kappa of 0.660. This drop points to systematic divergences between automated and human judgments. A qualitative follow-up analysis of the 33 disagreements indicated that these divergences most commonly arose from sarcasm, contextual ambiguity, target-sentiment mismatches, and inaccessible multimedia content, as documented in the human coders’ justifications (see also RQ5).

Concerning whether the level of agreement among LLMs differs significantly depending on whether their majority decision aligns with or diverges from human coding (RQ4), our findings reveal a statistically significant difference in the “agreement level” (defined as the proportion of LLMs assigning the modal sentiment) between aligned and divergent posts. Specifically, the mean agreement level was higher in aligned cases (0.931) than in divergent ones (0.806), indicating that concordance with human judgment is associated with greater inter-model consistency. Conversely, when the LLM majority diverged from human coding, internal agreement among models was lower, reflecting the presence of more complex or ambiguous content.

In practical terms, a mean agreement level of 0.931 does not mean that all five models agreed in 93% of aligned cases; rather, it indicates that an average of 4.65 out of 5 models concurred on the modal label when aligned with ground truth (reaching full 5/5 unanimity in 75.3% of aligned posts, 122 of 162), compared to an average of 4.03 out of 5 models when diverging (reaching 5/5 unanimity in 51.5% of divergent posts, 17 of 33). This distinction has important implications for applied workflows: while split decisions among models are a strong signal that human validation is needed, the fact that models still reached unanimous agreement in slightly over half of the posts where they disagreed with human coders shows that inter-model unanimity alone cannot guarantee validity and should be paired with targeted human auditing.

This study provides evidence of the inference capabilities of different LLMs in sentiment analysis classification; however, it is not without limitations. The most evident limitation is the relatively small sample size, which constrains the external generalizability of our findings. Only 195 X posts were analyzed, which (although arguably sufficient for testing

LLMs’ coding capabilities), limits the ability to draw conclusions applicable to broader sentiment contexts or large-scale content analysis. As such, this study should be viewed as a preliminary step toward exploring the performance of different LLMs in content analysis in general, and sentiment analysis in particular. Future research should aim to replicate our experimental conditions using larger and more diverse datasets.

In addition, although the dataset incorporated both textual and multimedia elements (images, videos, and external links), our qualitative analysis revealed that LLMs struggled to interpret broader audiovisual and linked contexts. While a second-phase reevaluation prompt was introduced to leverage static images for the vision-enabled models (ChatGPT, Gemini, and Claude), DeepSeek and Llama evaluated only textual inputs, and none of the models could inspect linked web pages or videos. Moreover, class-level performance varied substantially across models—particularly for positive sentiment (F1-scores ranging from 0.500 to 0.610 across individual models, and 0.635 for the majority) and neutral sentiment (0.548 to 0.800 across individual models, and 0.806 for the majority)—reflecting broader challenges in handling minority or nuanced classes rather than multimodal errors alone. The absence of a granular breakdown comparing error rates across specific media types (e.g., text-only posts vs. static images vs. linked videos) restricts our ability to isolate how much each modality contributed to classification discrepancies. Future work should therefore conduct media-stratified error analyses and test multimodal pipelines—such as integrating automated image captioning or video transcription—to better capture non-textual cues.

A further methodological limitation stems from a task-definition mismatch between the automated prompt and the human coding protocol. Specifically, the prompt instructed the LLMs to classify the overall sentiment of each post without explicitly specifying a target entity, whereas human annotators evaluated sentiment specifically in relation to Kamala Harris and her electoral prospects. In politically charged post-election discourse, general emotional tone and candidate-directed stance frequently diverge—for instance, posts expressing anger, grief, or frustration over Harris’s defeat carry a negative emotional tone while conveying a clearly supportive stance toward the candidate. Consequently, a portion of the observed discrepancies between LLM outputs and human ground truth reflects this difference between general sentiment polarity and target-specific stance rather than purely inferential failure by the models. Future studies applying LLMs to political content analysis should explicitly specify the sentiment target in the prompt (e.g., target-based sentiment or stance detection) to align automated instructions more closely with human coding rubrics.

The qualitative analysis of disagreements between LLMs and human coding relied on coders’ justifications, which identified recurrent themes such as sarcasm and ambiguity. While these insights provide valuable interpretive context, they remain subjective and were not quantitatively validated beyond the 33 diagreement cases. As such, the thematic categorization of discrepancies should be interpreted with caution and seen as exploratory rather than definitive.

Finally, the study employed five LLMs (GPT-4o-mini, DeepSeek-Reasoner, Claude 3.5 Sonnet (20241022), Gemini 1.5 Flash, and Llama 3.3 70B) selected for their availability and relevance at the time of the experiment. However, the specific model versions and their underlying training data may have introduced performance biases. For instance, Claude’s relatively high accuracy (0.845) might be attributed to its design emphasis on interpretability and reasoning. Additionally, the exclusion of other models, such as BERT or earlier GPT variants, limits the study’s comparability across a wider spectrum of model types. Future research should therefore consider a broader range of models to explore their inference capabilities in sentiment analysis.

# Conclusion

This study advances our understanding of large language models (LLMs) as tools for multimodal sentiment analysis, demonstrating their potential to approximate human judgment in classifying sentiments from politically charged social media posts on X. Our findings reveal that aggregating the inferences of five LLMs spanning distinct model families and design paradigms—ChatGPT, DeepSeek, Llama, Gemini, and Claude—achieves the highest overall performance (majority accuracy of 0.831, weighted F1 of 0.840, and Krippendorff’s Alpha of 0.663), modestly edging out the strongest individual model, Claude (accuracy 0.826, Table 1), by mitigating individual model biases. However, challenges in detecting sarcasm, contextual ambiguity, and multimedia cues, coupled with a modest sample size highlight areas for refinement. By showing that consensus enhances reliability and identifying specific limitations, this study underscores the promise of LLMs for automated content analysis while calling for larger, more diverse datasets and improved multimodal processing in future research. As LLMs continue to evolve, their integration into sentiment analysis protocols offers a transformative opportunity to streamline and scale the study of public attitudes, paving the way for more robust and nuanced applications in computational social science.

Conflict of interest.

On behalf of all authors, the corresponding author states that there is no conflict of interest.

Data Availability Statement.

The authors confirms that all data generated or analysed during this study are included within this article.

# References

Acheampong, F. A., Nunoo-Mensah, H., & Chen, W. (2021). Transformer models for text-based emotion detection: a review of BERT-based approaches. *Artificial Intelligence Review*, *54*(8), 5789-5829.

Amin, M. M., Mao, R., Cambria, E., & Schuller, B. W. (2024). A wide evaluation of ChatGPT on affective computing tasks. *IEEE Transactions on Affective Computing*.

Andersen, J. P., Degn, L., Fishberg, R., Graversen, E. K., Horbach, S. P., Schmidt, E. K., ... & Sørensen, M. P. (2025). Generative Artificial Intelligence (GenAI) in the research process–A survey of researchers’ practices and perceptions. *Technology in Society*, *81*, 102813.

Antypas, D., Preece, A., & Camacho-Collados, J. (2023). Negativity spreads faster: A large-scale multilingual twitter analysis on the role of sentiment in political communication. *Online Social Networks and Media*, *33*, 100242.

Bardin, L. (1986). Análisis de contenido. Madrid: Akal.

Belal, M., She, J., & Wong, S. (2023). Leveraging chatgpt as text annotation tool for sentiment analysis. *arXiv preprint arXiv:2306.17177*.

Berelson, B. (1952). Content analysis in communication research. Glencoe: Free Press

Cambria, E., Das, D., Bandyopadhyay, S., & Feraco, A. (2017). Affective computing and sentiment analysis. *A practical guide to sentiment analysis*, 1-10.

Devlin, J., Chang, M. W., Lee, K., & Toutanova, K. (2019, June). Bert: Pre-training of deep bidirectional transformers for language understanding. In *Proceedings of the 2019 conference of the North American chapter of the association for computational linguistics: human language technologies, volume 1 (long and short papers)* (pp. 4171-4186).

Domínguez-Díaz, A., Goyanes, M., de-Marcos, L., & Prado-Sánchez, V. P. (2024). Comparative analysis of automatic gender detection from names: evaluating the stability and performance of ChatGPT versus Namsor, and Gender-API. *PeerJ Computer Science*, *10*, e2378.

Downe-Wamboldt, B. (1992). Content analysis: Method, applications, and issues. *Health Care for Women International*, *13*(3), 313-321

Du, K., Xing, F., Mao, R., & Cambria, E. (2024). Financial sentiment analysis: Techniques and applications. *ACM Computing Surveys*, *56*(9), 1-42.

Fatouros, G., Soldatos, J., Kouroumali, K., Makridis, G., & Kyriazis, D. (2023). Transforming sentiment analysis in the financial domain with ChatGPT. *Machine Learning with Applications*, *14*, 100508.

Fitria, T. N. Artificial intelligence (AI) technology in OpenAI ChatGPT application: A review of ChatGPT in writing English essay. In ELT Forum: Journal of English Language Teaching 12(1), pp. 44-58, 2023.

Freelon, D. (2013). ReCal OIR: ordinal, interval, and ratio intercoder reliability as a web service. *International journal of internet science*, *8*(1).

Fu, Z., Hsu, Y. C., Chan, C. S., Lau, C. M., Liu, J., & Yip, P. S. F. (2024). Efficacy of ChatGPT in Cantonese sentiment analysis: comparative study. *Journal of Medical Internet Research*, *26*, e51069.

Gilardi, F., Alizadeh, M., & Kubli, M. (2023). ChatGPT outperforms crowd workers for text-annotation tasks. *Proceedings of the National Academy of Sciences*, *120*(30), e2305016120.

Goyanes, M., de-Marcos, L., & Domínguez-Díaz, A. (2024). Automatic gender detection: a methodological procedure and recommendations to computationally infer the gender from names with ChatGPT and gender APIs. *Scientometrics*, *129*(11), 6867-6888.

Goyanes, M., & De-Marcos, L. (2025). Protocolo metodológico para el desarrollo de análisis de contenido asistido por inteligencia artificial fiable y válido: guía práctica con ChatGPT. *Anuario ThinkEPI*, *19*.

Goyanes, M., & Piñeiro-Naval, V. (2024). Análisis de contenido en SPSS y KALPHA: Procedimiento para un Análisis Cuantitativo Fiable con la Kappa de Cohen y el Alpha de Krippendorff. *Estudios sobre el mensaje periodístico*, *30*(1), 123-140.

Hayes, A. F., & Krippendorff, K. (2007). Answering the call for a standard reliability measure for coding data. *Communication methods and measures*, *1*(1), 77-89.

Hoes, E., Altay, S., & Bermeo, J. (2023). Using ChatGPT to fight misinformation: ChatGPT nails 72% of 12,000 verified claims. *PsyArXiv*, *3*.

Holsti, O. R. (1968). Content Analysis. In G. Lindzey & E. Aronson (Eds.), The Handbook of Social Psychology (pp. 596-692). Oxford: Addison-Wesley.

Jackson, J. C., Watts, J., List, J. M., Puryear, C., Drabble, R., & Lindquist, K. A. (2022). From text to thought: How analyzing language can advance psychological science. *Perspectives on Psychological Science*, *17*(3), 805-826.

Jiao, W., Wang, W., Huang, J. T., Wang, X., Shi, S., & Tu, Z. (2023). Is ChatGPT a good translator? Yes with GPT-4 as the engine. *arXiv preprint arXiv:2301.08745*.

Jim, J. R., Talukder, M. A. R., Malakar, P., Kabir, M. M., Nur, K., & Mridha, M. F. (2024). Recent advancements and challenges of NLP-based sentiment analysis: A state-of-the-art review. *Natural Language Processing Journal*, 100059.

Kheiri, K., & Karimi, H. (2023). Sentimentgpt: Exploiting gpt for advanced sentiment analysis and its departure from current machine learning. *arXiv preprint arXiv:2307.10234*.

Krippendorff, K. (1990). Metodología de análisis de contenido. Teoría y práctica. Barcelona: Paidós Comunicación.

Krippendorff, K. (2004). Reliability in content analysis: Some common misconceptions and recommendations. *Human communication research*, *30*(3), 411-433.

Krippendorff, K. (2011). Agreement and information in the reliability of coding. *Communication methods and measures*, *5*(2), 93-112.

Krippendorff, K. (2019). *Content Analysis: An Introduction to Its Methodology* (4th Ed.). SAGE Publications.

Krugmann, J. O., & Hartmann, J. (2024). Sentiment analysis in the age of generative AI. *Customer Needs and Solutions*, *11*(1), 3.

Lee, L. W., Dabirian, A., McCarthy, I. P., & Kietzmann, J. (2020). Making sense of text: artificial intelligence-enabled content analysis. *European Journal of Marketing*, *54*(3), 615-644.

Lossio-Ventura, J. A., Weger, R., Lee, A. Y., Guinee, E. P., Chung, J., Atlas, L., ... & Pereira, F. (2024). A comparison of ChatGPT and fine-tuned open pre-trained transformers (OPT) against widely used sentiment analysis tools: sentiment analysis of COVID-19 survey data. *JMIR Mental Health*, *11*, e50150.

Marzi, G., Balzano, M., & Marchiori, D. (2024). K-Alpha calculator–krippendorff's alpha calculator: a user-friendly tool for computing krippendorff's alpha inter-rater reliability coefficient. *MethodsX*, *12*, 102545.

Matthes, J., & Kohring, M. (2008). The content analysis of media frames: Toward improving reliability and validity. *Journal of communication*, *58*(2), 258-279.

Neuendorf, K. A. (2017). The content analysis guidebook (2nd Ed.). Thousand Oaks, CA: Sage.

Oleinik, A., Popova, I., Kirdina, S., & Shatalova, T. (2014). On the choice of measures of reliability and validity in the content-analysis of texts. *Quality & Quantity*, *48*(5), 2703-2718.

Pang, X., Saif-Ur-Rahman, K. M., Berhane, S., Yao, X., Kothari, K., Taneri, P. E., ... & Devane, D. (2025). Comparing Artificial Intelligence and manual methods in systematic review processes: protocol for a systematic review. *Journal of Clinical Epidemiology*.

Potter, W. J., & Levine-Donnerstein, D. (1999). Rethinking validity and reliability in content analysis.

Reiss, M. V. (2023). Testing the reliability of chatgpt for text annotation and classification: A cautionary remark. *arXiv preprint arXiv:2304.11085*.

Rodríguez-Ibánez, M., Casánez-Ventura, A., Castejón-Mateos, F., & Cuenca-Jiménez, P. M. (2023). A review on sentiment analysis from social media platforms. *Expert Systems with Applications*, *223*, 119862.

Semeraro, A., Vilella, S., Improta, R., De Duro, E. S., Mohammad, S. M., Ruffo, G., & Stella, M. (2025). EmoAtlas: An emotional network analyzer of texts that merges psychological lexicons, artificial intelligence, and network science. *Behavior Research Methods*, *57*(2), 77.

Singh, J., Singh, G., & Singh, R. (2017). Optimization of sentiment analysis using machine learning classifiers. *Human-centric Computing and information Sciences*, *7*, 1-12.

Song, H., Tolochko, P., Eberl, J. M., Eisele, O., Greussing, E., Heidenreich, T., ... & Boomgaarden, H. G. (2020). In validations we trust? The impact of imperfect human annotations as a gold standard on the quality of validation of automated content analysis. *Political Communication*, *37*(4), 550-572.

Soroka, S. (2014). Reliability and validity in automated content analysis. In *Communication and language analysis in the corporate world* (pp. 352-363). IGI Global Scientific Publishing.

Tausczik, Y. R., & Pennebaker, J. W. (2010). The psychological meaning of words: LIWC and computerized text analysis methods. *Journal of language and social psychology*, *29*(1), 24-54.

Wang, Z., Xie, Q., Feng, Y., Ding, Z., Yang, Z., & Xia, R. (2023). Is ChatGPT a good sentiment analyzer? A preliminary study. *arXiv preprint arXiv:2304.04339*.

Wilkerson, J., & Casas, A. (2017). Large-scale computerized text analysis in political science: Opportunities and challenges. *Annual Review of Political Science*, *20*(1), 529-544.

Wimmer, R. D. & Dominick, J. R. (2011). Mass Media Research: An Introduction (9th Ed.). Boston: Wadsworth.

Wu, H., Wang, W., Wan, Y., Jiao, W., & Lyu, M. (2023). Chatgpt or grammarly? evaluating chatgpt on grammatical error correction benchmark. *arXiv preprint arXiv:2303.13648*.

Yasin, Y. M., Al-Hamad, A., Metersky, K., & Kehyayan, V. (2025). Incorporation of artificial intelligence into nursing research: A scoping review. *International nursing review*, *72*(1), e13013.

Zapf, A., Castell, S., Morawietz, L., & Karch, A. (2016). Measuring inter-rater reliability for nominal data–which coefficients and confidence intervals are appropriate?. *BMC medical research methodology*, *16*, 1-10.

# Tables

**Table 1.** *Pairwise Metrics for LLMs and Majority Decision Compared to Ground Truth*

| Coder | Pos | Neg | Neu | Acc | F1-W | F1-Pos | F1-Neg | F1-Neu | Kappa | Alpha |
|---|---|---|---|---|---|---|---|---|---|---|
| GPT | 26 | 127 | 42 | 0.795 | 0.793 | 0.526 | 0.860 | 0.773 | 0.594 | 0.594 |
| DeepSeek | 33 | 133 | 29 | 0.749 | 0.747 | 0.500 | 0.856 | 0.548 | 0.487 | 0.488 |
| Claude | 28 | 135 | 32 | 0.826 | 0.823 | 0.610 | 0.895 | 0.738 | 0.640 | 0.641 |
| Gemini | 40 | 128 | 27 | 0.810 | 0.816 | 0.563 | 0.880 | 0.800 | 0.623 | 0.623 |
| Llama | 44 | 130 | 21 | 0.790 | 0.795 | 0.560 | 0.874 | 0.704 | 0.578 | 0.577 |
| Majority (N=195) | 32 | 130 | 29 | 0.831 | 0.840 | 0.635 | 0.897 | 0.806 | 0.662 | 0.663 |
| Majority (N=191, excl. ties) | | | | 0.848 | 0.848 | 0.635 | 0.907 | 0.820 | 0.691 | 0.692 |

*Note.* Pos = Positives, Neg = Negatives, Neu = Neutrals, Acc = Accuracy, F1-W = Weighted F1-Score, F1-Pos = F1-Score Positive, F1-Neg = F1-Score Negative, F1-Neu = F1-Score Neutral, Kappa = Cohen’s Kappa, Alpha = Krippendorff’s Alpha. Metrics are rounded to three decimal places.

**Table 2.** *Interrater Reliability Metrics for Coder Groups*

| Group | Krippendorff’s Alpha | Avg. Pairwise Kappa |
|---|---|---|
| All LLMs (N = 195, ties as missing) | 0.739 | 0.743 |
| All LLMs + Majority (N = 191, excl. ties) | 0.760 | 0.760 |
| All LLMs + Ground Truth (N = 195) | 0.660 | 0.660 |

*Note.* Krippendorff’s Alpha and Avg. Pairwise Kappa are rounded to three decimal places. All LLMs includes five models (GPT, DeepSeek, Claude, Gemini, Llama). ‘All LLMs + Majority’ includes the five LLM models and their majority decision.